\documentclass[conference]{IEEEtran}
\usepackage[T1]{fontenc}
\usepackage{graphicx}
\usepackage{amsmath,amssymb}
\usepackage{cite}
\usepackage{url}
\usepackage[hidelinks]{hyperref}

\newcommand{\reffig}[1]{Fig.~\ref{#1}}
\newcommand{\reftab}[1]{Table~\ref{#1}}
\newcommand{\refsec}[1]{Sec.~\ref{#1}}

\begin{document}

\title{An Open-Source Simulator of Random Noise Attacks on Velodyne VLP-16 and VLP-32C LiDARs}

\author{\IEEEauthorblockN{Rokuto Nagata}
\IEEEauthorblockA{Independent Researcher}}

\maketitle

\begin{abstract}
LiDAR is vulnerable to spoofing attacks in which an adversary overwrites measurements with external laser pulses. Among them, the random noise attack is applicable to a wide range of LiDAR models. However, countermeasures are difficult to evaluate on a common basis: real measurement data are limited to a few static scenes, and the publicly available simulation generates noise points as independent uniform random numbers and lacks functions needed for evaluation, such as configurable attack conditions and per-point labels. This paper presents an open-source simulator that adds a random noise attack to existing point cloud data. The attack is described by four components on the range image: injection pattern, density, range error, and measurement range. The injection pattern is separated as an independent configurable factor so that sensor-specific patterns can be replaced. The simulator lets users specify the attacked frames and the attack direction, and outputs per-point labels that distinguish injected noise points from remaining points. We target Velodyne VLP-16 and VLP-32C, for which public real measurements are available. The simulator is publicly available at \url{https://github.com/ngtroku/lidar_rnoise_sim}.
\end{abstract}


\section{Introduction}%
Autonomous mobile systems obtain their autonomy through sensing.
Whether in a transport robot in a logistics warehouse or in an autonomous vehicle, localization and obstacle detection and avoidance are possible only if the surroundings are measured correctly.
Among the sensors used for this purpose, LiDAR is widely adopted as a primary sensor because it measures three-dimensional shapes over a wide area with high accuracy regardless of lighting conditions.
Autonomous systems therefore rely heavily on the correctness of LiDAR measurements.

Although LiDAR plays an important role in autonomous mobility,
it has been reported to be vulnerable to LiDAR spoofing attacks~\cite{Shin17,Cao19}.
In these attacks, a laser emitted by an attacker overwrites the measurements, which makes it possible to inject non-existent points and to remove real points~\cite{Jin23,Cao23}.
Among them, the point cloud removal attack by random noise (hereafter, the random noise attack) is applicable to a wide range of LiDAR models
and is a serious threat that greatly degrades the reliability of object detection~\cite{Sato24} and localization~\cite{Nagata}. This paper therefore targets this attack.

Despite the severity of this threat, there is no means to verify countermeasures against the random noise attack under controlled environments and attack conditions.
Reproducing the attack requires a high-power laser and dedicated equipment, and doing so on public roads or in warehouses in operation is difficult for both safety and legal reasons.
Consequently, the publicly available real measurements are limited to a few static scenes~\cite{Sato24,Nagata}.
Evaluation by simulation is also insufficient. Prior work~\cite{Sato24,Nagata} models the noise points produced by the attack as independent uniform random variables
and, as shown later, does not reproduce the pattern of noise points observed in real measurements. Yoshida \textit{et al.}~\cite{Yoshida26} handle the appearance of noise on a full-waveform representation,
but their implementation is not publicly available. Of these, only the implementation of Nagata \textit{et al.}~\cite{Nagata} is publicly available.
However, it remains a simplified simulation in that (i) the frames to attack cannot be selected,
(ii) the direction of the attack device cannot be specified explicitly, and
(iii) it does not output labels that distinguish the noise points added by the simulation from the remaining points, which are needed as ground truth for evaluating detection methods.

\begin{figure}[t]
  \centering
  \includegraphics[width=\columnwidth]{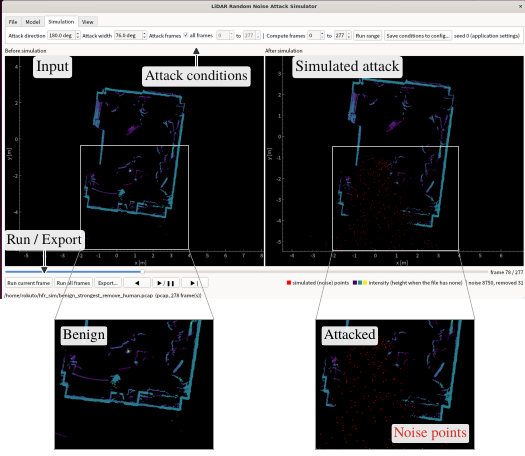}
  \caption{\textbf{Graphical user interface of the proposed simulator.}
  The left view shows the input point cloud and the right view shows the
  point cloud under the simulated random noise attack. The attack direction,
  the attack width, and the attack frames are changed from the ribbon while
  the application is running. The lower panels enlarge the marked regions;
  the injected noise points are drawn in red.}
  \label{fig:system}
\end{figure}

This paper therefore provides an open-source simulator of the random noise attack that supports widely used point cloud data formats and outputs the information needed to verify and evaluate countermeasures. The target LiDAR models are the Velodyne VLP-16 and VLP-32C, because real measurements under attack are publicly available for them, so the simulation results can be validated against real measurements. The contributions of this paper are as follows.
\begin{itemize}
	\item To the best of our knowledge, we are the first to consider, in a simulation of the random noise attack, the pattern of noise points observed in real measurements.
	\item We build a configurable simulation engine in which the injection pattern, density, range error, and measurement range of the noise points can each be adjusted independently and replaced with another model.
	\item We release an open-source simulator that allows the frames to attack and the attack direction to be specified and that outputs labels distinguishing the synthesized noise points from the remaining points.
\end{itemize}

\begin{figure*}[t]
 \centering
  \includegraphics[width=0.82\linewidth]{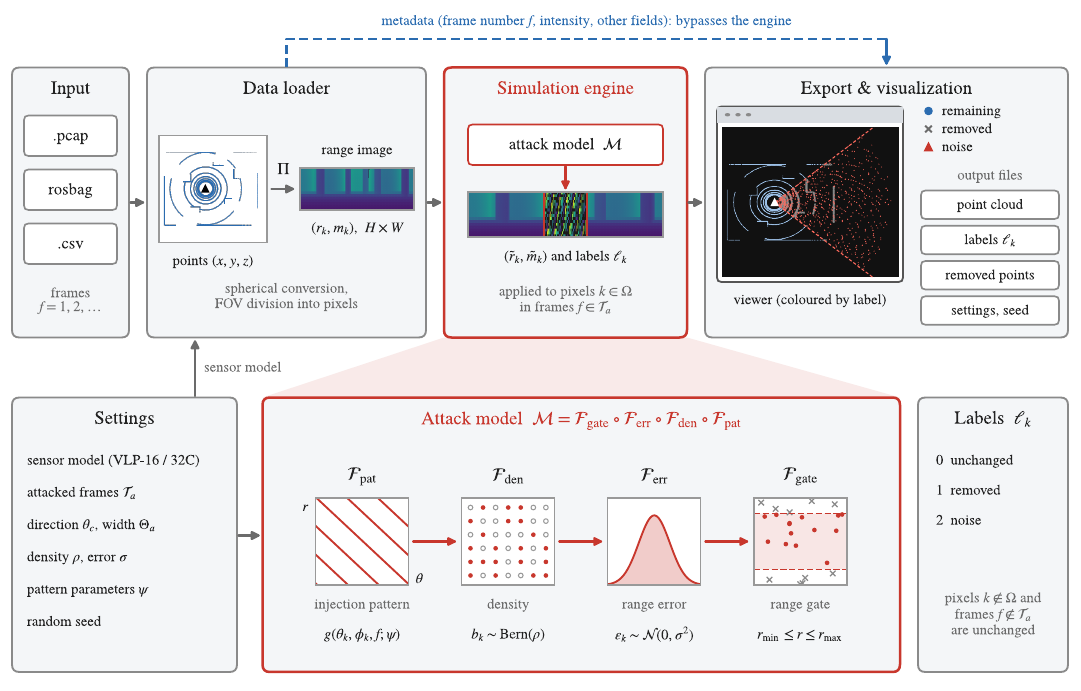}
  \caption{\textbf{Overview of the proposed simulator.}
  The simulator consists of three modules that process the data in order: a data loader, a simulation engine, and an export and visualization module.
  The input is point cloud data recorded without attack, given as a sequence of frames in a file format such as pcap, rosbag, or CSV.
  The data loader converts the point cloud of each frame into a range image, in which each pixel corresponds to one ray.
  The simulation engine applies the attack model $\mathcal{M}$ to the pixels in the attack range of the attacked frames and converts the result back into a point cloud.
  The export and visualization module writes the point cloud and the label of each ray to files and displays the point cloud colored by the labels.}
  \label{fig: overview}
\end{figure*}

\section{Related Work}%
\subsection{Random Noise Attack}%
\begin{figure}[h]
 \centering
  \includegraphics[width=\linewidth]{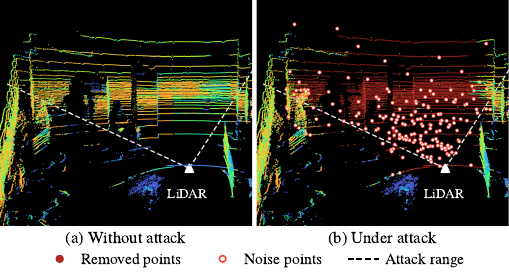}
  \caption{\textbf{Real measurement of a point cloud under the random noise attack of Sato \textit{et al.}~\cite{Sato24}.}
  (a) Without attack. (b) Under attack: the points in the attack range are removed, and noise points appear in their place.}
  \label{fig: real}
\end{figure}

LiDAR is vulnerable to LiDAR spoofing attacks, in which an external malicious laser tampers with the measurements~\cite{Shin17,Cao19}.
Among them, Sato \textit{et al.}~\cite{Sato24} demonstrated an attack that randomly overwrites the measurements
by continuously emitting laser pulses at a frequency higher than the firing frequency of the LiDAR. In the region under this attack, the original points are overwritten and salt-and-pepper-like noise points appear. Because the attack requires neither knowledge of the scanning pattern of the target LiDAR nor synchronization with it, it is applicable to a wide range of LiDAR models and can tamper with the point cloud over a horizontal angle of more than $80^\circ$~\cite{Sato24}. We refer to it as the random noise attack in this paper. \reffig{fig: real} shows an example of a real measurement of a point cloud under attack.

\subsection{Modeling of the Attack}%
There have been attempts to model the effect of the random noise attack on point clouds. Sato \textit{et al.}~\cite{Sato24}
modeled the range affected by the attack and the probability that each point disappears, based on real measurements.
That is, which points are tampered with is based on real measurements. In contrast, for the distance at which a tampered point appears,
an independent uniform distribution is assumed for each point, and no comparison of the resulting noise points with real measurements is presented.

Yoshida \textit{et al.}~\cite{Yoshida26} modeled the attack on a full-waveform representation. The attack is represented as a periodic pulse train with temporal jitter,
and the same waveform is assigned to rays fired simultaneously. The noise points are therefore not independent from point to point, and the model is more detailed than that of Sato \textit{et al.}
However, this model presupposes a setup that handles full waveforms, and no comparison of the synthesized point cloud itself with real measurements is presented.

Thus, while which points are tampered with has been modeled, the arrangement of the resulting noise points has not been compared with real measurements.

\subsection{Availability of Real Measurements}%
Few real measurements of point clouds under the random noise attack are publicly available. The attack requires a high-power laser and dedicated equipment, and carrying it out on public roads or in facilities in operation is difficult for both safety and legal reasons. The publicly available real measurements~\cite{Sato24,Nagata} are therefore limited to those recorded in a static state on private sites where safety can be ensured.

Under this constraint, nothing other than the recorded scenes and attack conditions can be tested.
Putting a countermeasure into practical use requires tests that vary the conditions, such as scenes in which the attack occurs while moving, different directions of the attack device and attack ranges, indoor and outdoor environments, and different surrounding structures,
to find the conditions under which the countermeasure fails. However, the real measurements do not cover these conditions, and recording new ones is difficult for the reasons above.
An evaluation based only on real measurements therefore amounts to a check under limited conditions.

\subsection{Simulation Attempts}%
\label{sec: sim-attempts}
To compensate for the lack of real measurements, simulations that add the attack to existing point cloud data have been carried out,
each with a different purpose. Sato \textit{et al.}~\cite{Sato24} proposed an attack that removes points
and applied their model to the point clouds of an existing dataset to evaluate its effect through the pipeline from the attack to object detection.
Nagata \textit{et al.}~\cite{Nagata} implemented a simulation that adds noise points drawn from independent uniform random numbers to the point cloud, to evaluate the effect on SLAM.
Yoshida \textit{et al.}~\cite{Yoshida26} synthesized full-waveform data from the point clouds of an existing dataset
and added attack pulses to develop a neural network that reconstructs the removed point cloud.

To the best of our knowledge, only the implementation of Nagata \textit{et al.}~\cite{Nagata} is publicly available among these.
This implementation is sufficient for its purpose of evaluating the effect on SLAM, but it has many shortcomings for use in evaluating countermeasures.
\reftab{tab: comparison} compares it with the proposed simulator.

First, the input is limited to ROS~1 rosbag files, so it cannot be applied directly to datasets distributed in other formats.
Second, it does not output labels that distinguish the noise points added by the simulation from the remaining points.
Without this ground truth, detection methods cannot be evaluated.
Third, it relies on many assumptions. Because it was built to evaluate SLAM, it assumes sequential data with a ground-truth trajectory
and uses the trajectory to decide whether each frame is attacked; neither the frames to attack nor the direction of the attack device can be specified explicitly.
It is therefore hard to apply to data without a ground-truth trajectory,
and tests that vary the start and end of the attack or the placement of the attacker are not possible. Fourth, the noise points are drawn from independent uniform distributions, and the ranging error is not considered.
The pattern observed in real measurements is therefore not reproduced, and it is unclear whether results obtained with the synthesized data also hold on real devices.

In summary, there is no publicly available simulator with which countermeasures against the random noise attack can be verified under controlled environments and attack conditions.

\begin{table}[t]
 \centering
 \caption{Comparison with the publicly available implementation}
 \label{tab: comparison}
 \footnotesize
 \setlength{\tabcolsep}{4pt}
 \begin{tabular}{@{}lcc@{}}
  \hline
  Item & Nagata \textit{et al.}~\cite{Nagata} & Proposed \\
  \hline
  \multicolumn{3}{@{}l}{\textit{Input}} \\
  \quad Point cloud format & rosbag (ROS 1) & \begin{tabular}[c]{@{}c@{}}pcap, rosbag,\\ CSV, PCD, PLY\end{tabular} \\
  \quad Supported LiDAR models & -- & VLP-16, VLP-32C \\
  \hline
  \multicolumn{3}{@{}l}{\textit{Attack conditions}} \\
  \quad Frames to attack & -- & \checkmark \\
  \quad Attack direction & -- & \checkmark \\
  \quad Width of the attack range & \checkmark & \checkmark \\
  \quad Density of noise points & -- & \checkmark \\
  \hline
  \multicolumn{3}{@{}l}{\textit{Simulated phenomena}} \\
  \quad Removal of points & \checkmark & \checkmark \\
  \quad Distance of noise points & Uniform distribution & Injection pattern \\
  \quad Range error & -- & \checkmark \\
  \quad Out-of-range point removal & \checkmark & \checkmark \\
  \hline
  \multicolumn{3}{@{}l}{\textit{Output}} \\
  \quad Point cloud under attack & \checkmark & \checkmark \\
  \quad Per-point labels & -- & \checkmark \\
  \quad Point cloud format & rosbag (ROS 1) & Same as input \\
  \hline
 \end{tabular}
\end{table}

\section{Methodology}%
\label{sec: method}
\subsection{Overview}%
\label{sec: overview}
The proposed simulator generates a point cloud under the random noise attack, $\mathcal{P}_{\mathrm{sim}}$, from point cloud data $\mathcal{P}$ acquired without attack by a Velodyne VLP-16 or VLP-32C.

The goal of the simulator is to provide a basis for evaluating the effect of the random noise attack on downstream processing and for evaluating countermeasures. To this end, it has the following four features, which correspond to the four shortcomings described in \refsec{sec: sim-attempts}.
\begin{itemize}
	\item \textbf{Support for various input formats:} Publicly available point cloud data come in various formats, whereas the existing implementation handles only ROS~1 rosbag files. The simulator reads the input as a point cloud for each frame and converts it into a common range image, so the same processing is applied regardless of the format.
	\item \textbf{Ground-truth output:} Evaluating a detection method requires ground truth indicating which points were produced by the attack. The simulator records how each ray was changed by the attack and outputs this together with the point cloud, so detection results can be scored point by point.
	\item \textbf{Attack conditions specified from the point cloud alone:} The existing implementation requires the ground truth of the trajectory to decide the frames to attack. The simulator needs only the point cloud as its source, and the frames to attack and the attack direction are given as settings. It can therefore be applied to data that contain no measurements other than the point cloud, and tests that vary the start and end of the attack or the placement of the attacker are possible.
	\item \textbf{Noise points based on real measurements and LiDAR specifications:} A model that draws noise points from independent uniform distributions does not reproduce the pattern observed in real measurements. The simulator decomposes how noise points appear into the injection pattern, density, range error, and measurement range, and determines each from real measurements and the specifications of the LiDAR model, so it can express the pattern observed in real measurements.%
\end{itemize}

To realize these features, the simulator consists of three modules: a data loader, a simulation engine, and an output and visualization module (\reffig{fig: overview}). The data loader converts the input files into range images; the simulation engine applies the attack model $\mathcal{M}$ on the range image and converts the result back into a point cloud; and the output and visualization module exports this point cloud together with the ground-truth labels and displays it. The whole process is expressed as
\begin{equation}
	\mathcal{P}_{\mathrm{sim}}=\Pi^{-1}\bigl(\mathcal{M}(\Pi(\mathcal{P}))\bigr),
	\label{eqn: pipeline}
\end{equation}
where $\Pi$ is the conversion from a point cloud to a range image. The details of each module are described in the following sections.

\subsection{Data Loader}%
\label{sec: loader}
The random noise attack acts on the individual rays fired by the LiDAR~\cite{Sato24}. Applying the attack model therefore requires a common, ray-based representation that does not depend on the input format. The data loader reads the input files as a set of point clouds of $N$ frames, $\{\mathcal{P}_f\}_{f=1}^{N}$, and converts the point cloud of each frame, $\mathcal{P}_f$, into a range image. This allows the subsequent simulation engine to apply the same processing regardless of the input format.

Five input formats are supported: pcap, rosbag, CSV, PCD, and PLY. The pcap format records the packets sent by the LiDAR as they are and is supported to handle data obtained directly from the sensor. The rosbag format is the standard recording format in ROS and is widely used to distribute publicly available datasets~\cite{Ramezani20,Yin22}. CSV is the format exported by VeloView, the standard viewer for Velodyne sensors. PCD and PLY are formats commonly used by point cloud processing libraries and are supported to connect with the input and output of other processing. A pcap or rosbag file contains multiple frames in one file, whereas CSV, PCD, and PLY store one frame per file.

The Cartesian coordinates of the points alone are not sufficient for simulating the attack, for two reasons. (i) A Cartesian point cloud holds as points only the rays whose reflection returned and does not even record the existence of the rays whose reflection did not return. Consequently, although a point can be removed from a ray that had one, no operation can be defined that produces a point on a ray that had none. (ii) The quantities of the attack model, such as the azimuth of the attack range, the distance along the ray, and the ranging error, are all given in terms of the direction and distance of a ray and cannot be handled directly in Cartesian coordinates. We therefore use the range image as the ray-based representation. The range image has every ray in the field of view as a pixel, and each pixel corresponds to the direction of a ray, so it resolves both problems above.

The data loader takes the point cloud of one frame, $\mathcal{P}_f=\{(x_n,y_n,z_n)\}$, as input and outputs a range image $\mathbf{R}_f\in\mathbb{R}^{H\times W\times 2}$. $\mathbf{R}_f$ is a grid that divides the field of view of the LiDAR into $H$ cells in elevation and $W$ cells in azimuth, and each pixel corresponds to one ray. The two channels are the distance $r$ of the ray and the presence of a point, $m\in\{0,1\}$. $H$ is the number of lasers of the LiDAR model, and $W$ is determined by the azimuth resolution $\Delta\theta$ as $W=2\pi/\Delta\theta$. In the conversion, each point is first converted into spherical coordinates:
\begin{equation}
	r=\sqrt{x^2+y^2+z^2},\quad
	\theta=\operatorname{atan2}(x,y),\quad
	\phi=\arcsin\frac{z}{r}.
	\label{eqn: spherical}
\end{equation}
Next, each point is assigned to a pixel $(i,j)$ according to the intervals to which its elevation and azimuth belong:
\begin{equation}
	i=\bigl\{\,i'\ \bigm|\ \phi\in[\,b_{i'},\,b_{i'+1})\bigr\},\qquad
	j=\Bigl\lfloor\frac{\theta}{\Delta\theta}\Bigr\rfloor \bmod W,
	\label{eqn: pixel}
\end{equation}
where $b_0<\dots<b_H$ are boundaries defined so that each interval contains the elevation of exactly one laser. A pixel to which a point is assigned is set to $\mathbf{R}_f(i,j)=(r,1)$; when multiple points are assigned to one pixel, the nearest point is kept. A pixel to which no point is assigned is set to $\mathbf{R}_f(i,j)=(0,0)$, as a ray whose reflection did not return. In the following, the pixels are numbered serially by $k$, and we write $r_k$ and $m_k$ for the distance and the presence of a point at pixel $k$, and $\theta_k$ and $\phi_k$ for the azimuth and elevation of the pixel center.

\subsection{Simulation Engine}%
\label{sec: engine}
The simulation engine applies the attack model $\mathcal{M}$ to the range image and converts the result back into a Cartesian point cloud by the inverse conversion $\Pi^{-1}$. To the rays in the attack range $\Omega$, $\mathcal{M}$ applies the following four operations in order: (i) the injection pattern $\mathcal{F}_{\mathrm{pat}}$, which overwrites the distance; (ii) the density $\mathcal{F}_{\mathrm{den}}$, which determines whether a ray is overwritten; (iii) the error $\mathcal{F}_{\mathrm{err}}$, which adds variation to the distance; and (iv) $\mathcal{F}_{\mathrm{gate}}$, which removes points outside the measurement range.
\begin{equation}
	\mathcal{M}=\mathcal{F}_{\mathrm{gate}}\circ\mathcal{F}_{\mathrm{err}}\circ\mathcal{F}_{\mathrm{den}}\circ\mathcal{F}_{\mathrm{pat}}
	\label{eqn: composition}
\end{equation}
The four operations are independent of one another, and the parameters of each can be adjusted separately. Each operation can also be replaced with another implementation that has the same input and output. For example, replacing the injection pattern with an independent uniform distribution yields the same noise points as the existing models~\cite{Sato24,Nagata}.

\subsubsection{Attack Range}%
The effect of the attack is limited to a certain azimuth range centered on the direction of the attack device~\cite{Sato24}. The set $\Omega$ of rays in this range is defined by the center azimuth $\theta_c$ and the width $\Theta_a$:
\begin{equation}
	\Omega=\Bigl\{\,k\ \Bigm|\ |\theta_k-\theta_c|\le\tfrac{\Theta_a}{2}\Bigr\}.
	\label{eqn: omega}
\end{equation}
The model acts only on the rays in $\Omega$ and leaves the other rays unchanged.
The frames to attack are specified as a set of frame numbers, $\mathcal{T}_a$. Frames not in $\mathcal{T}_a$ are left unchanged. This makes it possible to create scenes in which the attack starts partway through a run or in which only a specific section is attacked.

\subsubsection{Injection Pattern}%
The injection pattern determines the distance at which an overwritten ray appears. We express it as a function of the direction of the ray, that is, the azimuth and elevation of the pixel, and the frame number $f$:
\begin{equation}
	\mathcal{F}_{\mathrm{pat}}:\ r_k\ \mapsto\ g(\theta_k,\phi_k,f;\,\boldsymbol{\psi}).
	\label{eqn: pattern}
\end{equation}
The original distance $r_k$ is overwritten and is therefore not an argument of $g$. Differences within a frame are expressed by the direction of the ray, and changes across frames by the frame number, so the time of each point is not needed as an argument. The parameters $\boldsymbol{\psi}$ describe the geometry of the pattern. For the patterns of evenly spaced parallel lines identified in \refsec{sec: identify}, they are the spacing $P$, the slope $a$, and the intercept $b_0$ of the lines, that is, $\boldsymbol{\psi}=(P,a,b_0)$. Their values are determined by the combination of the target LiDAR and the attack device. Therefore, once $\boldsymbol{\psi}$ is obtained from real measurements for a given combination, the attack by the same combination can be simulated on point clouds of any environment.

\subsubsection{Density}%
Not all rays in the attack range are overwritten. Sato \textit{et al.}~\cite{Sato24} model whether a ray is overwritten by the attack as a Bernoulli trial with a probability for each azimuth. In their measurements, this probability is nearly 1 at the center of the attack range and decreases symmetrically from the center toward the edges. We follow this model and give the probability as a symmetric function $p(\Delta\theta)$ of the angle from the center, $\Delta\theta_k=|\theta_k-\theta_c|$:
\begin{equation}
	\mathcal{F}_{\mathrm{den}}:\ m_k\ \mapsto\ b_k,\qquad b_k\sim\mathrm{Bernoulli}\bigl(p(\Delta\theta_k)\bigr),
	\label{eqn: density}
\end{equation}
\begin{equation}
	p(\Delta\theta)=
	\begin{cases}
	1 & \Delta\theta\le\theta_p,\\[2pt]
	\dfrac{1}{2}\Bigl(1+\cos\pi\dfrac{\Delta\theta-\theta_p}{\theta_e-\theta_p}\Bigr) & \theta_p<\Delta\theta<\theta_e,\\[6pt]
	0 & \Delta\theta\ge\theta_e,
	\end{cases}
	\label{eqn: hit-profile}
\end{equation}
where $\theta_e=\Theta_a/2$ is the edge of the attack range and $\theta_p$ is the edge of the interval in which the probability is 1. Rays that are not overwritten are left as they are. Let $R$ be the average success rate over the whole attack range. Because $p$ is symmetric about the center of the attack range, the average over the whole range equals the average over one side, $0\le\Delta\theta\le\theta_e$, so $p$ must satisfy
\begin{equation}
	\frac{1}{\theta_e}\int_0^{\theta_e}p(\Delta\theta)\,d(\Delta\theta)=R.
	\label{eqn: rate-constraint}
\end{equation}
For \eqref{eqn: hit-profile}, the left-hand side equals $(\theta_p+\theta_e)/2\theta_e$, so given the width of the attack range and the success rate, $\theta_p$ is determined as $\theta_p=(2R-1)\,\theta_e$.

\subsubsection{Error and Measurement Range}%
The overwritten distance varies around the injection pattern. We approximate this variation by a normal distribution with mean 0 and standard deviation $\sigma$, and determine $\sigma$ from the ranging accuracy given in the specifications of the LiDAR model~\cite{VLP16,VLP32C}:
\begin{equation}
	\mathcal{F}_{\mathrm{err}}:\ r\ \mapsto\ r+\varepsilon_k,\qquad \varepsilon_k\sim\mathcal{N}(0,\sigma^2).
	\label{eqn: error}
\end{equation}
Finally, because a LiDAR does not output distances outside its measurement range $[r_{\min},r_{\max}]$, $\mathcal{F}_{\mathrm{gate}}$ makes a ray whose distance is outside this range output no point. For overwritten rays, the upper limit of the distance of noise points determined from real measurements, $r_{\mathrm{hi}}$, is used in place of $r_{\max}$.

Combining the attack range with the measurement range, the output of the simulation engine for pixel $k$ is
\begin{equation}
	(\tilde r_k,\tilde m_k)=
	\begin{cases}
	(r'_k,m'_k) & \text{if } k\in\Omega \text{ and } r_{\min}\le r'_k\le r_{\max},\\
	(0,0) & \text{if } k\in\Omega \text{ and } r'_k\notin[r_{\min},r_{\max}],\\
	(r_k,m_k) & \text{otherwise},
	\end{cases}
	\label{eqn: apply}
\end{equation}
where $(r'_k,m'_k)=(\mathcal{F}_{\mathrm{err}}\circ\mathcal{F}_{\mathrm{den}}\circ\mathcal{F}_{\mathrm{pat}})(r_k,m_k)$ is the ray after the first three operations. The first two cases correspond to $\mathcal{F}_{\mathrm{gate}}$, and the third leaves the rays outside the attack range unchanged.

\subsection{Output and Visualization}%
\label{sec: output}
Using the simulation results requires two things. One is that the point cloud under attack can be fed, in the same format as the original data, to what is being evaluated, such as a countermeasure or an existing application. The other is ground truth indicating which points were produced by the attack. The output and visualization module therefore receives from the simulation engine the point cloud under attack $\mathcal{P}_{\mathrm{sim},f}$, the range image $\tilde{\mathbf{R}}_f$, and the label of each ray, and exports them to files and displays them on the screen.

The output point cloud has the same format as the input file. This allows it to be fed, without modification, to the processing that read the original data. In addition, a label $\ell_k$ indicating how each ray was changed by the attack is output:
\begin{equation}
	\ell_k=
	\begin{cases}
	0 & \text{unchanged},\\
	1 & \text{removed},\\
	2 & \text{noise}.
	\end{cases}
	\label{eqn: label}
\end{equation}
Here, ``removed'' means that the ray had a point and has none after the attack, and ``noise'' means a point produced by the attack. Each point of the output point cloud has $\ell_k\in\{0,2\}$, which distinguishes the remaining points from the noise points. Because removed points are not contained in the output point cloud, a label image in which $\ell_k$ is arranged on the same $H\times W$ grid as the range image is output separately from the point cloud. When the input is in a format that contains multiple frames in one file, such as rosbag or pcap, the point cloud of each frame can also be output in a one-frame-per-file format (CSV, PCD, or PLY).

All output data can be opened with widely available viewers. However, when checking results while changing the attack conditions, it is more efficient to run the simulation and check the results in one continuous workflow than to reopen exported files in a separate viewer. The module therefore has a function to display the results on the spot. The point clouds before and after the attack are displayed side by side, and the point cloud after the attack is colored by the label $\ell_k$. The displayed frame can be advanced one at a time, so how the point cloud changes before and after the start or end of the attack can be checked. The display can be switched between a bird's-eye view and a three-dimensional view.

\section{Experiments}%
\label{sec: experiments}
The goal of this section is to actually build the simulator designed in \refsec{sec: method} and to run it. To this end, \refsec{sec: settings} defines the experimental conditions, \refsec{sec: identify} identifies the injection pattern from real measurements, and \refsec{sec: demo} demonstrates the operation of the simulator with the identified injection pattern.

\subsection{Experimental Settings}%
\label{sec: settings}
We define the parameters of the simulator in three groups: (1) those determined by the hardware specifications of the LiDAR, (2) those that must be determined from real measurements, and (3) those given as settings so that the user can try different conditions. The target LiDAR models are the Velodyne VLP-16 and VLP-32C, and the parameters are summarized in \reftab{tab: params}. Unless otherwise noted, the following experiments use these settings.

\textbf{Hardware specifications:} The size of the range image, $H\times W$, is determined by the number of lasers $H$ and the azimuth resolution $\Delta\theta$. At a rotation rate of 10~Hz, $\Delta\theta=0.2^\circ$ and $W=1800$. The division in elevation follows the elevation of each laser, and the measurement range $[r_{\min}, r_{\max}]$ follows the specifications of the LiDAR model~\cite{VLP16,VLP32C}. The standard deviation of the range error, $\sigma$, is also determined from the ranging accuracy given in the specifications.

\textbf{Parameters determined from real measurements:} The parameters of the injection pattern $g$, the upper limit of the distance at which noise points appear, $r_{\mathrm{hi}}$, and the parameters of the probability that a ray is overwritten, $p(\Delta\theta)$, are not determined by the specifications. The parameters of the injection pattern and $r_{\mathrm{hi}}$ are determined from the real measurements described below. The parameters of $p(\Delta\theta)$ are determined from the width of the attack range and the success rate reported by Sato \textit{et al.}~\cite{Sato24}. All of them are described in \refsec{sec: identify}.

\textbf{Parameters given as settings:} The set of frames to attack, $\mathcal{T}_a$, the center azimuth of the attack, $\theta_c$, and the width of the attack range, $\Theta_a$, are specified by the user.

\textbf{Real measurements:} We use publicly available recordings of point clouds under the random noise attack. For the VLP-16, we use five recordings in total: four by Sato \textit{et al.}~\cite{Sato24} and one by Nagata \textit{et al.}~\cite{Nagata}. Three of them were recorded indoors and two outdoors. For the VLP-32C, we use one indoor recording by Sato \textit{et al.}~\cite{Sato24}. In all recordings, the attack device is placed a few meters from the LiDAR. The attack frequency and the exact distance to the attack device are not stated in the public information. Each recording includes frames of the same scene recorded without attack. These are used as a reference when extracting noise points in \refsec{sec: identify}.

\begin{table*}[t]
 \centering
 \caption{Parameters used in the experiments}
 \label{tab: params}
 \footnotesize
 \begin{tabular}{llccc}
  \hline
  Group & Parameter & Symbol & VLP-16 & VLP-32C \\
  \hline
  Hardware specifications & Number of lasers & $H$ & 16 & 32 \\
   & Elevation range & -- & $-15^\circ$ to $15^\circ$ ($2^\circ$ steps) & $-25^\circ$ to $15^\circ$ (non-uniform) \\
   & Azimuth resolution (10 Hz) & $\Delta\theta$ & $0.2^\circ$ & $0.2^\circ$ \\
   & Number of azimuth divisions & $W$ & 1800 & 1800 \\
   & Measurement range & $[r_{\min}, r_{\max}]$ & 0--100 m & 0--200 m \\
   & Standard deviation of range error & $\sigma$ & 0.03 m & 0.03 m \\
  \hline
  Determined from real measurements & Injection pattern & $P,\ a,\ b_0$ & \refsec{sec: identify} & \refsec{sec: identify} \\
   & Upper limit of noise-point distance & $r_{\mathrm{hi}}$ & 121.75 m & 218.0 m \\
   & Edge of the interval with probability 1 & $\theta_p$ & \refsec{sec: identify} & \refsec{sec: identify} \\
  \hline
  Given as settings & Frames to attack & $\mathcal{T}_a$ & -- & -- \\
   & Center azimuth of the attack & $\theta_c$ & -- & -- \\
   & Width of the attack range & $\Theta_a$ & -- & -- \\
  \hline
 \end{tabular}
\end{table*}

\subsection{Identification of the Injection Pattern}%
\label{sec: identify}
In this section, we determine, from the real measurements and previously reported values, the expression of the injection pattern $g$, the upper limit of the distance at which noise points appear, $r_{\mathrm{hi}}$, and the probability that a ray is overwritten, $p(\Delta\theta)$, in this order.

\begin{figure}[t]
 \centering
  \includegraphics[width=\linewidth]{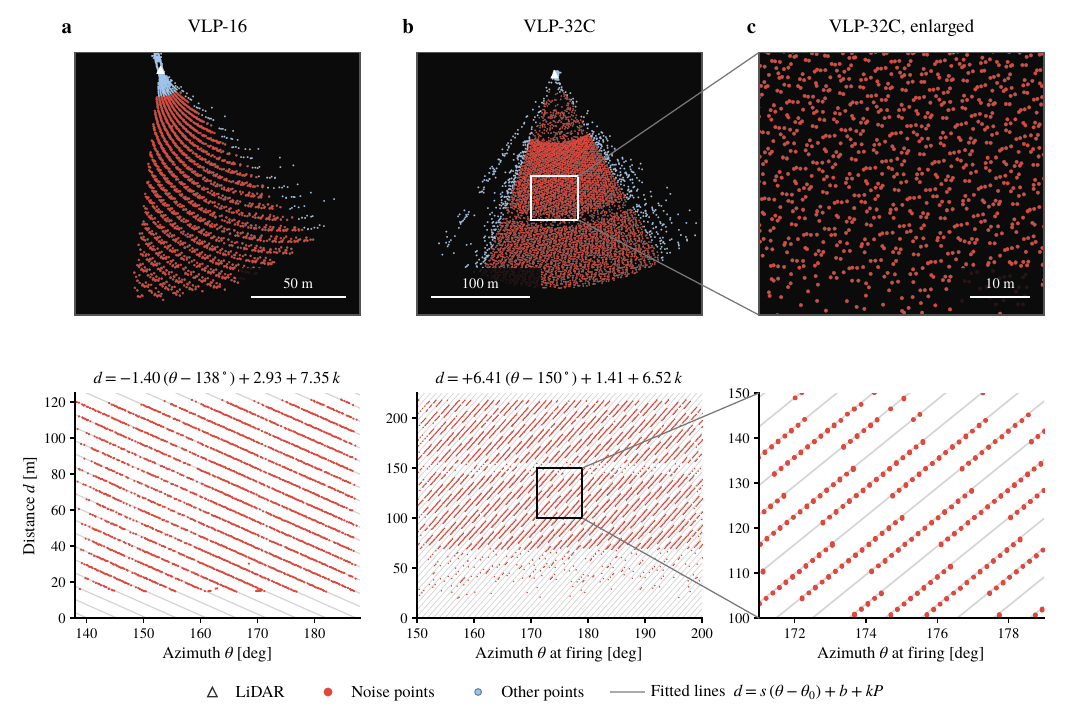}
  \caption{Noise points in one frame of two recordings: (a) VLP-16, (b) VLP-32C, and (c) an enlarged view of (b). Top: point clouds. Bottom: the same noise points in the azimuth--distance plane, where they form evenly spaced parallel lines; gray lines show the fitted model.}
  \label{fig: lines}
\end{figure}

\textbf{Identification of the noise pattern:} From each frame, we extract as noise points the points that lie in the azimuth range under attack and whose distance is at least $d_{\min}$. $d_{\min}$ is set for each recording so that points of objects actually present in the scene are excluded. When the extracted points are placed on a plane whose axes are the azimuth $\theta$ and the distance $d$, they form a group of evenly spaced parallel lines (\reffig{fig: lines}). We therefore express the noise points of one frame as
\begin{equation}
	d=s\,(\theta-\theta_0)+b+kP,\qquad k\in\mathbb{Z},
	\label{eqn: frame-lines}
\end{equation}
where $s$ is the slope, $b$ is the intercept, $P$ is the spacing of the lines, and $\theta_0$ is the start of the azimuth range.

A group of evenly spaced parallel lines can be regarded as a plane wave on this plane. Letting $u$ be the frequency in the azimuth direction and $v$ the frequency in the distance direction, point $i$ has the phase $2\pi(u\theta_i+vd_i)$ with respect to this wave. If all points lie on the lines, all phases are equal. We therefore search for the $(u,v)$ that maximizes the phase coherence
\begin{equation}
	C(u,v)=\left|\frac{1}{N}\sum_{i=1}^{N}\exp\bigl(2\pi\mathrm{i}\,(u\,\theta_i+v\,d_i)\bigr)\right|.
	\label{eqn: coherence}
\end{equation}
The search has two stages. First, the points are counted on a fine grid, and $C$ for all $(u,v)$ is obtained at once from its two-dimensional Fourier transform. Because the same points also lie on other line groups with narrower spacing and different orientations, among the candidates whose $C$ is at least 0.9 times the maximum, the one with the widest spacing is selected. Next, near that candidate, the $(u,v)$ that maximizes $C$ is recomputed using the points before they are counted on the grid. From the obtained $(u,v)$ and the argument $\alpha$ of the sum at that point, we set
\begin{equation}
	P=\frac{1}{v},\qquad s=-\frac{u}{v},\qquad b=\Bigl(\frac{\alpha}{2\pi}\bmod 1\Bigr)P.
	\label{eqn: line-params}
\end{equation}

The intercept $b$ changes from frame to frame, because the line group is continuous with respect to the firing time. Over a series of frames in which the same line group persists, letting $t$ be the firing time, the points of all frames lie on a single line group
\begin{equation}
	d=a\,t+b_0+kP.
	\label{eqn: time-lines}
\end{equation}
Here, $a$ is the slope per unit firing time and is related to $s$ by $s=a/\omega$, where $\omega$ is the rotation speed. $a$ and $b_0$ are obtained by the same method, starting from the values obtained for one frame and doubling the number of frames used at each step. The number of frames is increased gradually to prevent the fit from slipping by one line between frames.

\textbf{Injection pattern $g$:} From the above, letting $T_f$ be the time at which frame $f$ passes the azimuth $\theta_0$, we express the injection pattern as
\begin{equation}
	\begin{aligned}
	g(\theta_k,f)&=\frac{a}{\omega}\,(\theta_k-\theta_0)+\beta_f+nP,\\
	\beta_f&=(a\,T_f+b_0)\bmod P.
	\end{aligned}
	\label{eqn: g-result}
\end{equation}
The identified $P$ and $a$ are shown in \reftab{tab: lines}. The values are the medians of the values obtained for each interval in which the same line group persists. Five kinds of line groups with different spacings and slopes appeared in the real measurements. The line group differs between recordings and also switches between intervals within one recording. However, all five kinds can be expressed by \eqref{eqn: g-result}, and they differ only in the values of $P$ and $a$. Measuring the fitting error by the RMS of the distance from each noise point to the nearest line, it was 0.12--0.24~m depending on the line group.
For the VLP-32C, each laser has an azimuth offset $\delta_i$, so $\theta_k$ is replaced with $\theta_k-\delta_i$.

\textbf{Upper limit of the distance $r_{\mathrm{hi}}$:} In the real measurements, noise points appear much farther than the points of objects actually present (\reffig{fig: lines}). We therefore take the maximum distance of the points in a frame as $r_{\mathrm{hi}}$. As a result, $r_{\mathrm{hi}}=121.75$~m for the VLP-16 and $r_{\mathrm{hi}}=218.0$~m for the VLP-32C.

\textbf{Overwrite probability $p(\Delta\theta)$:} The parameters of $p(\Delta\theta)$ are determined not from the real measurements but from the values reported by Sato \textit{et al.}~\cite{Sato24}. They report the azimuth range over which points are removed by the attack and the success rate within that range as $85.8^\circ$ and 78.1\% for the VLP-16, and $76.0^\circ$ and 72.2\% for the VLP-32C. Taking these as the width of the attack range $\Theta_a$ and the success rate $R$, and solving the relation $\theta_p=(2R-1)\,\theta_e$ of \refsec{sec: engine}, we obtain $\theta_e=42.9^\circ$ and $\theta_p=24.1^\circ$ for the VLP-16, and $\theta_e=38.0^\circ$ and $\theta_p=16.9^\circ$ for the VLP-32C.

\begin{table}[t]
 \centering
 \caption{Spacing and slope of the identified line patterns}
 \label{tab: lines}
 \footnotesize
 \begin{tabular}{cccc}
  \hline
  Line group & Spacing $P$ [m] & Slope $a$ [m/ms] & Observed on \\
  \hline
  A & 6.516 & $+22.66$ & VLP-16, VLP-32C \\
  B & 3.261 & $+22.60$ & VLP-16 \\
  C & 7.345 & $-5.09$ & VLP-16 \\
  D & 2.349 & $+4.86$ & VLP-16 \\
  E & 1.753 & $+6.15$ & VLP-16 \\
  \hline
 \end{tabular}
\end{table}

\subsection{Demonstration of the Simulator}%
\label{sec: demo}
Finally, we present the simulator we built and confirm that it has the four features listed in \refsec{sec: overview}.

\textbf{Experimental settings:} The target LiDAR is the VLP-16. As input, we used a recording published by Sato \textit{et al.}~\cite{Sato24} and applied the simulation to a frame without attack. For the injection pattern and $r_{\mathrm{hi}}$, we used the values determined in \refsec{sec: identify}. That noise points based on real measurements and the LiDAR specifications are obtained is confirmed by comparing the generated point cloud with a real measurement of a frame under attack in the same recording. For this comparison, the attack direction and range were manually matched to the range in which the noise points appear in the real measurement. We also compare with a model in which the distance of each noise point is drawn from a uniform distribution over $[0, r_{\mathrm{hi}}]$. This corresponds to the distribution assumed in the simulation of Nagata \textit{et al.}~\cite{Nagata}, and it was applied to the same rays that the proposed model overwrote. The comparison is qualitative and concerns the shape of the point clouds.

\textbf{Results:} \reffig{fig:system} shows the simulator. It reads point clouds in five formats: pcap, rosbag, CSV, PCD, and PLY. Simply by giving the attack direction, the attack range, and the frames to attack on the screen, the point cloud with the simulated attack is displayed side by side with the input point cloud, and no information other than the point cloud is needed to specify the attack conditions. The generated point cloud is exported together with the label of each point.

\begin{figure}[t]
  \centering
  \includegraphics[width=\linewidth]{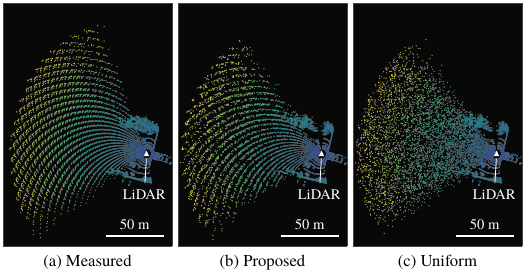}
  \caption{\textbf{Simulated points compared with a measured attack on the VLP-16.}
  Top views of point clouds, colored by the distance from the LiDAR.
  The target LiDAR is the Velodyne VLP-16 in all three panels.
  (a) A frame recorded with a VLP-16 under a random noise attack.
  (b) The proposed model, with the parameters for the VLP-16, applied to a
  frame of the same scene.
  (c) The same rays as (b) with the distance of each noise point drawn
  from a uniform distribution, as assumed in the simulation of
  Nagata \textit{et al.}~\cite{Nagata}.
  The noise points in (a) are aligned along arcs.
  The uniform-distribution model in (c) fills the attacked range without this
  arrangement, whereas the proposed model in (b) reproduces the arcs.
  (a) and (b) are different frames of the same recording.}
  \label{fig: qualitative}
\end{figure}

Next, we check with \reffig{fig: qualitative} whether the generated point cloud has noise points based on real measurements. In the real measurement (\reffig{fig: qualitative}(a)), noise points appear in a fan-shaped range and are aligned along arcs within it. The uniform-distribution model (\reffig{fig: qualitative}(c)) fills the same range with noise points but does not have this arrangement. In contrast, with the proposed model (\reffig{fig: qualitative}(b)), arcs with the same orientation as in the real measurement appear.

\section{Conclusion}%
\label{sec: conclusion}
This paper proposed a simulator of the random noise attack on LiDAR. The simulator targets the Velodyne VLP-16 and VLP-32C, takes point clouds in five widely used formats as input, and outputs point clouds with the simulated attack together with a ground-truth label for each point. The attack conditions can be specified from the point cloud alone. The injection pattern of the noise points was identified from publicly available real measurements. In a qualitative comparison with a real measurement of the VLP-16, arcs that do not appear with a model that draws the distance from a uniform distribution appeared in the point cloud generated by the proposed model. The simulator is publicly available as open source\footnote{\url{https://github.com/ngtroku/lidar_rnoise_sim}}.

\end{document}